\documentclass{article}
\usepackage{spconf,amsmath,graphicx}
\usepackage{lipsum}  
\usepackage{euscript}
\usepackage{hyperref}

\title{REINFORCEMENT TRACTOGRAPHY: A HYBRID APPROACH FOR \\
       ROBUST SEGMENTATION OF COMPLEX FIBER BUNDLES}
\name{Ryan P. Cabeen, Arthur W. Toga \thanks{This work was supported by NIH grant P41EB015922.}}
\address{Laboratory of Neuro Imaging,
Stevens Institute for Neuroimaging and Informatics,  \\
Keck School of Medicine of USC, 
University of Southern California,
Los Angeles CA, USA}

\begin{document}

\maketitle

\begin{abstract}

We develop and evaluate a novel hybrid tractography algorithm for improved
segmentation of complex fiber bundles from diffusion magnetic resonance imaging
datasets.  We propose an approach inspired by reinforcement learning that
combines the strengths of both probabilistic and deterministic tractography to
better resolve pathways dominated by crossing fibers.  Given a fiber bundle
query, our approach first explores an array of possible pathways
probabilistically, and then exploits this information with streamline
tractography using globally optimal fiber compartment assignment in a
conditional random field.  We quantitatively evaluated our approach in
comparison with deterministic and probabilistic approaches using a realistic
phantom with Tractometer and 88 test-retest scans from the Human Connectome
Project.  We found that the proposed hybrid method offers improved accuracy
with phantom data and more biologically plausible topographic organization and
higher reliability with in vivo data.  This demonstrates the benefits of
combining tractography approaches and indicates opportunities for integrating
reinforcement learning strategies into tractograpy algorithms.

\end{abstract}

\begin{keywords}
tractography, diffusion MRI, acoustic radiations, reinforcement learning,
machine learning 
\end{keywords}

\section{INTRODUCTION}
\label{sec:intro}

Tractography is the only non-invasive method for reconstructing brain fiber
bundle pathways in vivo, which makes it a valuable scientific tool for
neuroscience research and biomedical applications
\cite{jeurissen2019diffusion}.  One of its goals is to produce mathematical
models of fiber bundles from coherent patterns of fiber orientations obtained
from diffusion magnetic resonance imaging (dMRI) data; however, this is
complicated by the presence of crossing fibers, partial volume effects, and
inherent ambiguities as an inverse problem \cite{maier2017challenge}
\cite{jeurissen2019diffusion}.  Learning-based approaches are emerging as a
practical solution for segmenting fiber bundles across subjects
\cite{wasserthal2019combined}; however, classical tractography approaches are
still essential for generating high fidelity training data and for analyzing
individual and unusual cases, e.g.  ex-vivo scans, non-human subjects, surgical
cases, etc.  Most existing classical solutions can be broadly categorized as
deterministic, probabilistic, or global \cite{jeurissen2019diffusion}, with
each having distinct performance characteristics with respect to anatomical
accuracy, false positive rate, computational cost, and ability to find complex
connections \cite{pujol2015dti} \cite{nath2019tractography}
\cite{maier2017challenge}.  As there exist distinct strengths and weaknesses of
modern tractography algorithms \cite{schilling2019limits}, there is an
opportunity for making better methods by deriving hybrid algorithms that
leverage the relative advantages of these different approaches.  

This paper investigates a novel hybrid tractography algorithm that takes
inspiration from reinforcement learning to improve the reconstruction of fiber
bundles dominated by crossing fibers.  We propose a multi-stage approach that
uses a reinforcement learning strategy of exploitation and exploration.  For
given a fiber bundle query, our algorithm first explores the array of possible
pathways probabilistically, and then exploits this information with streamline
tractography using globally optimal fiber compartment assignment.  We
formulate the compartment assignment problem using a conditional random field
guided by prior probabilistic tracking with a spatial smoothness criteria.  We
evaluated our proposed approach using a realistic digital phantom and compared
its performance to existing approaches using Tractometer, and we also applied
the method to the reconstruction of the acoustic radiations in a large cohort
of high quality in vivo scans to assess its biological plausibility, robustness
to variation in brain morphometry, and scan-rescan reliability. 

\section{METHODS}
\label{sec:methods}

\begin{figure*}[htb]
\centering
\includegraphics[]{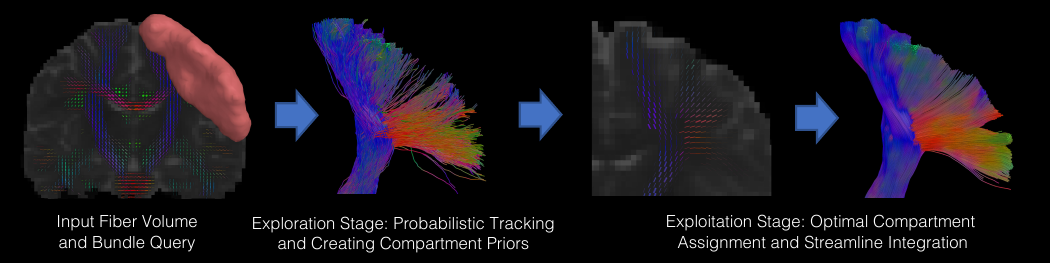}
\caption{An illustration of the proposed hybrid tractography algorithm
showing the input query and image data and stages for exploitation and
exploration.  The shown data depict the corticospinal tract from the ISMRM 2015
Tractography Challenge}
\label{fig:workflow}
\end{figure*}

The primary goal of this work is to investigate how probabilistic and
deterministic tractography algorithms can be hybridized to improve their
performance.  Reinforcement learning offers motivation for pursuing this idea,
as we observe that probabilistic and deterministic tracking map reasonably well
onto the exploration and exploitation stages that drive such systems.
Generally speaking, the exploration stage involves the gathering of information
that may be useful for solving a given problem, and the exploitation phase
makes the best decision possible with the information at hand.  These steps are
typically iterated in one of a variety of schemes, but here, we consider
something akin to an epsilon-first strategy \cite{tran2010epsilon}, in which a
single pass of exploration and exploitation is taken.   

We have developed this plan into a hybrid tractography algorithm that bridges
probabilistic and deterministic approaches with a framework for optimal
compartment selection.  The workflow takes a fiber bundle query, in the form of
typical inclusion and exclusion masks, and makes a simplifying assumption that
each voxel contains a single optimal compartment that represents the given
bundle.  Our experiments used the multi-fiber ball-and-sticks diffusion model
\cite{behrens2007probabilistic} implemented in FSL; however, an analogous
workflow could be implemented using peak orientations and amplitudes from fiber
orientation distributions.  Our methods and experiments were implemented in the
Quantitative Imaging Toolkit (QIT) \cite{cabeen2018quantitative}
\footnote{http://cabeen.io/qitwiki}
\footnote{https://resource.loni.usc.edu/resources/downloads}.  We denote the
set of voxels of the image volume as $\EuScript{V}$ with arbitrary individual
voxels $p$ and $q$, where each voxel $p$ contains up to $K$ fiber compartments
that are parameterized by a fiber orientation $v_{p}^{k}$ and volume fraction
$f_{p}^{k}$.  The number of compartments $K$ is determined during diffusion
model fitting, and the volume fractions are expected to be positive and have a
sum less than or equal to one, to permit the modeling of free water.  A label
map $L$ for a given bundle represents the index of the optimal compartment in
each voxel, with $L_{p} \in {0, 1, ..., K}$, with zero indicating no match.
The algorithm is illustrated in Figure \ref{fig:workflow} and described below. 

\subsection{Exploration}

A primary advantage of probabilistic tractography is its ability to explore a
wide range of possible pathways through its repeated application
\cite{behrens2007probabilistic}.  This is unlike deterministic tracking, which
uses a restricted set of directions for propagating streamlines that match the
nearest principal fiber orientation \cite{cabeen2016kernel}.  On the other
hand, probabilistic tracks can also take a tortuous route in forming
connections, creating disorganized bundle reconstructions and possibly taking
invalid paths.  However, we have observed that the voxel-wise average of
orientations of dense probabilistic tracks are far more organized than the
tracks themselves, and thus, they offer an avenue for tractography refinement.
These factors motivated our use of probabilistic tracking in a first stage of
our hybridized pipeline, in which the goal is to explore a wide array of
possible paths that form the bundle being queried.  We use the following
tracking parameters: a large angle threshold of 85 degrees; dense seeding with
10 seeds per voxel; a minimum volume fraction of 0.075; random sampling of
fiber orientations around peaks directions with a fixed standard deviation of
0.15 \cite{wasserthal2019combined}, and track filtering to meet the fiber
bundle query criteria.  We finally compute a tract orientation map
\cite{wasserthal2019combined} to summarize the most likely orientation
$\mu_{p}$ of the probabilistic tracks passing through voxel $p$ and retain it
for use as a prior on the optimal compartment in the exploitation stage, which
is described next.

\subsection{Exploitation}

The algorithm then aims to exploit the information gained through probabilistic
tracking by first estimating the optimal fiber compartment for each voxel that
best represents the queried bundle and then subsequently reconstructing it with
streamline integration.  We frame the compartment assignment problem as
inference on Bayesian graphical model with priors based on the probabilistic
tract orientation map and spatial smoothness. Specifically, we build a
conditional random field (CRF) \cite{lafferty2001conditional} whose minimal
energy state (E) corresponds to the optimal compartment labeling $L$: 

\begin{equation}
E(L) = \sum_{p \in \EuScript{V}} U_{p}(L_{p}) + \gamma \sum_{(p, q) \in \EuScript{N}} V_{pq}(L_{p}, L_{q})  
\end{equation}

\noindent which is the sum of terms for unary (U) and pairwise (V) potentials.
The unary potential gives preference to compartments that match the tract
orientation map, $U_p(k) = 1 - | v_{p}^{k} \cdot \mu_{p} |^{2}$, and the
pairwise potential gives preference to orientationally aligned compartments,
$V_{pq}(a, b) = 1 - | v_{p}^{a} \cdot v_{q}^{b} |^{2}$.  The pairwise potential
is defined over the possible pairs from 6-neighborhoods $\EuScript{N}$, and
$\gamma$ is a hyperparameter controlling the spatial smoothness. We initialize
with the compartments nearest to $\mu_{p}$ within the bundle and optimize the
CRF with the iterated conditional modes algorithm until convergence. Once the
optimal compartments are found, all others are excluded, and streamline
tractography is performed with similar parameters as those used in the
exploration stage \cite{cabeen2016kernel}, and the final bundle is obtained by
applying the bundle query criteria.

\section{EXPERIMENTS AND RESULTS}
\label{sec:results}

We evaluated the proposed hybrid tractography algorithm and compared its
performance to typical deterministic and probabilistic approaches using a
realistic digital phantom and an application to modeling the acoustic
radiations. 

\subsection{Evaluation with a realistic phantom}

Our first experiment used a realistic digital phantom from the 2015 ISMRM
tractography challenge \cite{maier2017challenge}. Briefly, this phantom was
created by creating 25 ground truth bundles from in vivo human dMRI data and
then synthesizing a digital dMRI phantom depicting only these bundles.  Our
experiments used distinct inclusion masks for each bundle to represent the
cortical and subcortical brain areas connected by each bundle.  We ran
deterministic, probabilistic, and the proposed hybrid tractography using
these inclusion masks as bundle query criteria.  We controlled the experiment
by using identical tracking parameters and matching seedpoints, which were
precomputed with 10 samples per voxel.  Tractography was implemented in QIT and
the probabilistic and determinisitic conditions matched the analogous parts
of the hybrid tractography algorithm.  We measured performance relative
to the ground truth bundles using the standalone implementation of
Tractometer \cite{cote2013tractometer}, which provides the following metrics:
invalid connections (IC), valid connections (VC), no connections (NC), spatial
agreement (F1), and fiber count (FC).  Our results are reported in Table
\ref{table:tractometer}.

\subsection{Evaluation with the acoustic radiations}

We further evaluated our approach through an evaluation of the reconstruction
of the acoustic radiations (AR).  The AR are a component of the auditory
pathway that relays information from the medial geniculate nucleus to primary
auditory cortex on the transverse temporal gyrus.  The AR crosses substantial
vertical thalamic and longitudinal pathways that complicate AR reconstruction,
but comparisons with blunt micro-dissections have shown some promise of
probabilistic tractography in AR modeling \cite{maffei2018topography}.
However, Maffei et al. also observed notable issues such as noisy model
geometry and numerous false positives, which impact the anatomical plausibility
of AR models made with probabilistic tracking.  Tractography models with
topographic regularity are potentially valuable \cite{aydogan2018tracking}, so
we chose the AR as test case for our approach; furthermore, we included an
additional evaluation metric to measure topographic regularity as a gauge of
anatomical plausibility.  We computed the endpoint correlation (EC), a simple
index of bundle coherency, with the following procedure: orient the bundle to
have consistent starts and ends, sample 5000 pairs of tracks, compute the
distances between each pair for both the starts and ends, and finally compute
the Pearson correlation coefficient between corresponding endpoint distances.
A high EC would indicate that the pattern of inter-curve distances at the start
of the bundle is statistically similar to the corresponding ones at the end,
thus preserving some basic level of topographic organization.

\begin{figure*}[htb]
\centering
\includegraphics[]{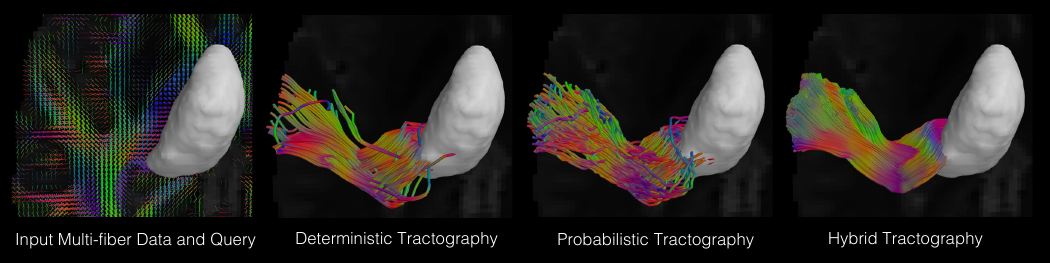}
\caption{Qualitative comparison of tractography results from modeling the acoustic radiations in HCP.}
\label{fig:acoustic}
\end{figure*}

\begin{figure*}[htb]
\centering
\includegraphics[]{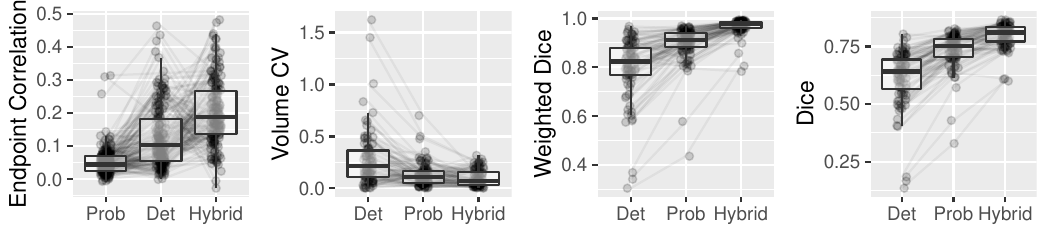}
\caption{Quantitative tractography results from modeling the acoustic
radiations in HCP data, comparing deterministic (Det) and probabilistic (Prob)
tracking with the proposed method (Hybrid) in terms of topography and
reproducibility.}
\label{fig:plots}
\end{figure*}

Our experiments examined AR reconstruction using data from the Human Connectome
Project (HCP) \cite{sotiropoulos2013advances} with approval from the USC
institutional review board.  We used an atlas-based approach to query the AR,
with inclusion ROIs that were manually drawn to match the expected beginning and
end of the left and right AR. To ensure consistent seeding conditions when
comparing methods, 10000 seed points were sampled per bundle in atlas space.
We deformed these inclusion masks and seed points from the group template to
each subject's native space using DTI-TK \cite{zhang2006deformable}, and we
compared deterministic and probabilistic approaches to the proposed
hybrid tractography algorithm using identical tracking parameters to the
previous experiment.  We extracted the left and right AR from 88 scans
comprising the test-rest portion of the HCP data, and we measured the EC and
three measures of scan-rescan reproducibilty.  Specifically, we looked at the
coefficient of variation (CV) of the total bundle volumes, and following
intra-subject registration, we measured the voxel-wise spatial agreement using
both the standard and weighted forms of the Dice coefficient
\cite{cousineau2017test}.  The resulting AR models are shown in Figure
\ref{fig:acoustic} and are plotted in Figure \ref{fig:plots}.

\begin{table}[htb]
\caption{Tractometer and topographic regularity results comparing the
performance of the hybrid approach with standard deterministic and
probabilistic approaches, which were run under identical tracking, seeding, and
selection criteria.\vspace{1em}}
\rule{0pt}{4ex} 
\label{table:tractometer}
\centering
\renewcommand{\arraystretch}{1.5}
\begin{tabular}{lrrrrrr}
\hline
Method        & IC   & VC   & NC    & F1   & EC   & FC \\ 
\hline
Probab. & 17\% & 83\% & 0.5\% & 65\% & 9\% & 4977 \\ 
Determ. & 17\% & 83\% & 0.5\% & 65\% & 10\% & 5197 \\ 
Hybrid  & {\bf 13\%} & {\bf 86\%} & {\bf 0.3\%} & {\bf 67\%} & {\bf 22\%} & {\bf 8574} \\ 
\hline
\end{tabular}
\end{table}

\section{DISCUSSION AND CONCLUSIONS}
\label{sec:discussion}

Our results demonstrate a number of benefits of the proposed hybrid 
tractography approach.  In particular, the Tractometer results show a
consistent improvement in reconstruction accuracy across the phantom fiber
bundles, as evidenced by increased valid connections and the F1 spatial
agreement measure, as well as decreased invalid and incomplete connections
(Table \ref{table:tractometer}).  Furthermore, our analysis of the AR
demonstrated how the proposed refinforcement tractography algorithm can produce
more biologically plausible, i.e. topographically coherent, bundles with
robustness to changes in brain morphometry across typical changes across a
typical adult population. The AR is a valuable test case, as it includes sharp
turns, fanning, and a substantial crossings with longitudinal and projection
pathways (Fig. \ref{fig:acoustic}).  Our quantitative analysis showed that the
proposed hybrid method provides greater reliability than either deterministic
or probabilistic tracking alone, as shown by a lower volume CV and higher dice
scores (Fig. \ref{fig:plots}).  Our approach makes a simplifying assumption of
a single compartment per voxel, and the results lend some support to this
assumption as a useful simplification for improving tracking.  Furthermore, our
results showed that, under identical seeding conditions, the proposed 
approach included a greater proportion of the seeds in the final
bundle, suggesting some measure of greater efficiency.

It should be noted that there are, of course, other probabilistic and
deterministic tracking algorithms than tested here, and a more extensive
evaluation would be required to draw broad conclusions regarding the relative
performance of hybridized tractography.  However, the experimental design of
our evaluation was tightly controlled for potential confounds, such as software
implementation, seed placement, and tracking parameters, so what we can
conclude is that the hybridization of probabilistic and deterministic
approaches is indeed a useful and promising direction for improving
tractography methods.  Furthermore, the framework of reinforcement learning may
prove to be a fruitful direction for such approaches.  We explored a basic
system here, but it demonstrates how probabilistic and deterministic approaches
map logically onto exploration and exploitation schemes.  We used optimal
compartment assignment as a way to bridge these two, but there are possibly
other interesting and valuable intermediates. 

In summary, we have presented a novel hybrid tractography algorithm that is
designed with inspiration from reinforcement learning to leverage the strengths
of both probabilistic and deterministic tractography algorithms through
distinct stages for exploration and exploitation.  Our experiments indicate
that such a hybrid approach offers benefits for the reconstruction of complex
fiber bundles that are dominated by crossing fibers, such as the acoustic
radiations.  In particular, the resulting fiber bundle models tend to have
fewer false positive tracks and greater topographic coherence.  This
demonstrates the benefits of combining tractography approaches, and it
highlights the opportunities ahead for integrating reinforcement learning
strategies into tractography algorithms. Our implementation is available online
as part of the Quantitative Imaging Toolkit.

% Topographic tractography
% \cite{wang2018modeling}
% \cite{aydogan2018tractography}
%
% \cite{cousineau2017test}
% \cite{van2013wu}
% \cite{wassermann2013describing}
% 
% \cite{maddah2008unified}
% \cite{o2007automatic}
% \cite{lawes2008atlas}
% \cite{de2011atlasing}
% \cite{yendiki2011automated}
% \cite{wasserthal2018tractseg}
% \cite{catani2008diffusion}
% \cite{fillard2011quantitative}
% HCP data
% \cite{sotiropoulos2013advances}.
%
% \cite{rheault2017bundle}
% 

\newpage

\bibliographystyle{IEEEbib}
\bibliography{paper}

\end{document}